\documentclass[letterpaper]{article} 
\usepackage[hyperlinks]{aaai2027}  
\usepackage[hyphens]{url}  
\usepackage{graphicx} 
\usepackage{natbib}  
\usepackage{caption} 
\usepackage{algorithm}
\usepackage{algorithmic}
\usepackage{multirow}
\usepackage{newfloat}
\usepackage{listings}
\DeclareCaptionStyle{ruled}{labelfont=normalfont,labelsep=colon,strut=off} 
\floatstyle{ruled}
\newfloat{listing}{tb}{lst}{}
\floatname{listing}{Listing}

\usepackage{booktabs}
\usepackage{amsmath}
\usepackage{amsfonts}
\usepackage[hidelinks]{hyperref}

\title{Part-Conditioned Point Cloud Completion: From Whole-Shape Recovery to Controllable Part Reconstruction}
\author{
    Wenba Li,
    Xianrong Yao,
    Xiuheng Wang\corresponding,
    Yang Gao,
    Zhanpeng Jin
}
\affiliations{
    School of Future Technology, South China University of Technology\\

    \{202411094441, 202320163223, xiuhengwang, gaoyang2025, zjin\}@scut.edu.cn
}

\begin{document}

\maketitle

\begin{abstract}
Existing point cloud completion methods reconstruct whole objects and cannot control which semantic parts are generated. We introduce part-conditioned point cloud completion, which reconstructs specified parts from a partial point cloud and target part IDs. We construct the Part-conditioned Point Cloud Completion (PPCC) dataset by combining ShapeNetPart annotations with the PCN sampling protocol, covering single-part and multi-part targets. We adapt mainstream completion methods using a Transformer-based condition encoder, gated feature fusion, and top-k point-count selection. Alongside Chamfer Distance, we propose point-count prediction accuracy and part reconstruction accuracy. Experiments on several representative methods demonstrate the general applicability of the adaptation framework while revealing substantial performance differences across these methods.
\end{abstract}

\begin{links}
    \link{Code}{https://github.com/WenbaLi/PPCC}
    \link{Published version}{https://aaai.org/example/extended-version}
\end{links}

\section{Introduction}
\begin{figure}[t]
\centering
\includegraphics[width=\columnwidth]{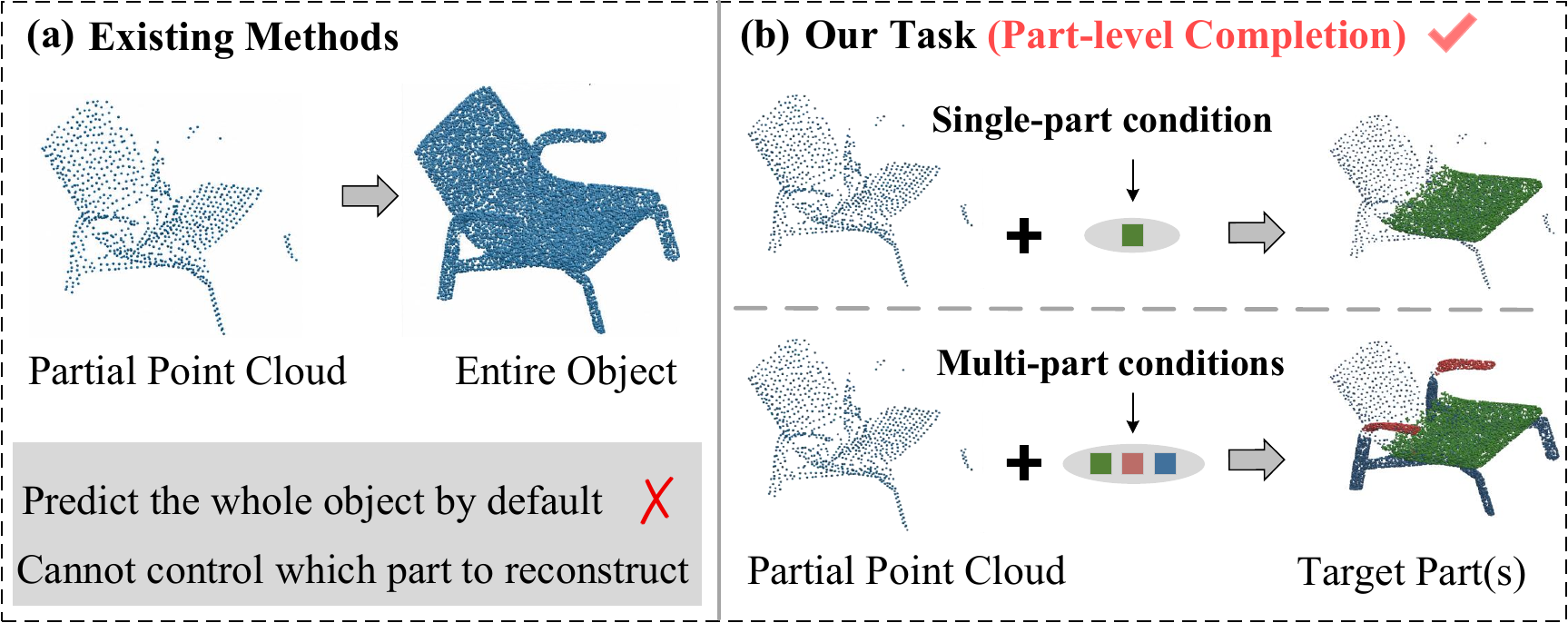}
\caption{Overview of the proposed part-conditioned point cloud completion task. (a) Conventional point cloud completion reconstructs the whole object from a partial input. (b) Part-conditioned point cloud completion reconstructs the specified semantic parts according to target part conditions.}
\label{fig:task_overview}
\end{figure}

Point cloud completion aims to recover complete $3$D geometry from incomplete observations. However, information loss caused by occlusion and sensor limitations makes this task inherently challenging~\cite{romanelli2026survey}. Most existing methods are trained with complete object point clouds and predict the whole shape by default~\cite{yu2021pointr,wang2022softpool,yu2023adapointr}, as illustrated in Figure~\ref{fig:task_overview}(a). Recent advances in architectures and objective functions still largely follow this whole-shape reconstruction formulation~\cite{wen2023pmpnet,zhu2023svdformer,li2026fcd}. As a result, these methods mainly optimize global geometric completeness, leaving the intended local semantic target unspecified. This limits their applicability to scenarios such as local repair, interactive editing, or task-oriented completion, where the reconstruction focus may be a specific structure or task-relevant region rather than the entire shape~\cite{wu2026tosc,wu2026partdextog}. Whole-shape completion followed by part extraction is feasible but depends on both completion and segmentation accuracy. In contrast, part-aware shape generation and editing studies treat semantic parts as controllable units for local modification, mixing, or regeneration while preserving the rest of the shape~\cite{li2021spgan,li2022editvae,zhang2024sgas}.

Inspired by semantic part controllability, we introduce part-conditioned point cloud completion, as shown in Figure~\ref{fig:task_overview}(b). Given a partial point cloud and one or more target part IDs, the model predicts a part-conditioned completion comprising the observed partial geometry and the specified semantic parts, rather than reconstructing the complete object. This task presents two major challenges. First, part-level completion is not a reduced version of whole-shape completion: the model must infer fine local details for the target part from limited visible context and attach the result coherently to the partial input~\cite{li2023proxyformer}. Second, part conditions are tied to category-specific part structures rather than fixed templates; when multiple parts are specified, the model must reason over valid part combinations and their assembly layout~\cite{wu2020pqnet}.

The absence of suitable datasets is another major obstacle to progress in this direction. Mainstream point cloud completion datasets, including PCN~\cite{yuan2018pcn}, Completion3D~\cite{tchapmi2019topnet}, and MVP~\cite{pan2021vrcnet}, primarily provide paired partial and complete object point clouds but lack part-level target point clouds and part-condition annotations. Although point cloud part segmentation datasets such as ShapeNetPart~\cite{yi2016shapenetpart} and PartNet~\cite{mo2019partnet} provide part labels, they do not offer completion supervision from partial observations to specified part point clouds. Existing datasets therefore cannot directly support part-conditioned point cloud completion.

To fill this gap, we construct the Part-conditioned Point Cloud Completion (PPCC) dataset by combining public completion data with part segmentation annotations. 
Further, we introduce a lightweight part-condition adaptation mechanism into mainstream completion models to generate local structures specified by part conditions. 
These extend conventional point cloud completion from ``partial point cloud to complete object'' to ``partial point cloud and part condition to target object''. Our contributions are summarized as follows:

\subsection{Main Contributions}

\begin{enumerate}
  \item We introduce the problem of part-conditioned point cloud completion, and construct a part-level completion dataset by converting public point cloud segmentation annotations into supervision for single-part and multi-part completion.
  \item We design a lightweight part-conditioned adaptation framework that introduces part ID encoding, conditional fusion, and top-k point-count selection into mainstream point cloud completion methods to support controllable part completion.
  \item We propose evaluation metrics tailored to part reconstruction, including point-count prediction accuracy and part reconstruction accuracy, to assess part-level completion quality. Experiments evaluate the proposed dataset and adaptation framework.
\end{enumerate}

\section{Related Work}
In this section, we review the related work on point cloud completion and the recent advances in part-level 3D understanding, which are connected to this work.

\subsection{Point Cloud Completion}

Point cloud completion recovers complete 3D shapes from partial point clouds. Early methods mainly followed encoder-decoder designs, with PCN predicting complete shapes in a coarse-to-fine manner~\cite{yuan2018pcn}. Later approaches improved dense geometry and local detail modeling, including MSN with parametric surface elements~\cite{liu2020msn} and GRNet with regular grid representations~\cite{xie2020grnet}. Recent methods further exploit attention and multi-stage generation. PoinTr~\cite{yu2021pointr} formulates completion as set-to-set translation; SeedFormer~\cite{zhou2022seedformer} and SnowflakeNet~\cite{xiang2021snowflakenet} expand sparse seeds into dense point clouds; FBNet refines early representations through feedback connections~\cite{yan2022fbnet}; AnchorFormer preserves local patterns using discriminative anchor nodes~\cite{chen2023anchorformer}; PointAttN uses attention-driven representations for point cloud completion~\cite{wang2024pointattn}; PointSea employs self-structure augmentation and dual generators for global-to-local completion~\cite{zhu2025pointsea}; and SymmCompletion leverages symmetry guidance to improve completion fidelity and consistency~\cite{yan2025symmcompletion}. Multimodal completion further introduces image cues to compensate for missing geometry, but its objective remains structurally consistent complete-shape recovery~\cite{luo2026rethinking}. Despite these advances, their objective remains whole-object recovery from partial observations.

Most existing point cloud completion methods take only a partial point cloud as input and produce a complete object point cloud by default. Their focus is global geometric completeness rather than condition-controlled generation of specific semantic parts. However, some studies explore controllable completion and editing. SALAD~\cite{koo2023salad} adopts part-level latent diffusion, while P2M2-Net~\cite{jiang2024p2m2net} regenerates pre-removed parts across three categories using text prompts. Our work instead focuses on supervised part reconstruction from partial observations using only category and part IDs, with a 16-category benchmark and unified model adaptation and evaluation.

\subsection{Point Cloud Part Segmentation}

Part-conditioned point cloud completion requires explicit part semantics and is therefore closely related to point cloud part segmentation. Part segmentation typically takes a complete or nearly complete point cloud as input and assigns each point a semantic part label, such as wing, fuselage, and tail for airplanes or backrest, seat, and legs for chairs. Early methods such as PointNet~\cite{qi2017pointnet} and PointNet++~\cite{qi2017pointnetpp} learn point-wise features directly from unordered point sets and predict part labels by combining global and local features. DGCNN~\cite{wang2019dgcnn} further improves local geometry modeling through dynamic graph structures. Recent studies extend this direction toward more generalizable and controllable part understanding, including intermediate supervision search~\cite{liu2022autogpart}, graph-regulated neighborhood aggregation~\cite{du2024grn}, part-level feature fields~\cite{liu2025partfield}, and prompt-driven 3D part segmentation~\cite{deng2026geosam2}. These studies demonstrate that part structures in 3D point clouds are learnable, and can provide a semantic basis for the part-conditioned completion task.

From a data perspective, datasets such as ShapeNetPart~\cite{yi2016shapenetpart} and PartNet~\cite{mo2019partnet} already provide mature part-level semantic annotations. They identify the parts composing a complete object and the part membership of each point, making them a valuable foundation for constructing part-level completion supervision. We observe that point cloud part segmentation and completion are naturally complementary: the former provides explicit part semantics by assigning part-level labels or queryable semantic features to point sets~\cite{ma2025find3d}, while the latter recovers missing geometry from partial observations~\cite{chen2024pointldm}. Motivated by this complementarity, we incorporate semantic part annotations into the completion process and formulate part-conditioned point cloud completion, which reconstructs specified part geometry from partial inputs. 
Unlike point-wise semantic classification, this task jointly infers the target part's geometry and spatial location while preserving geometric consistency with the visible structure, making it a more challenging generative task. 

\begin{figure*}[t]
\centering
\includegraphics[width=\textwidth]{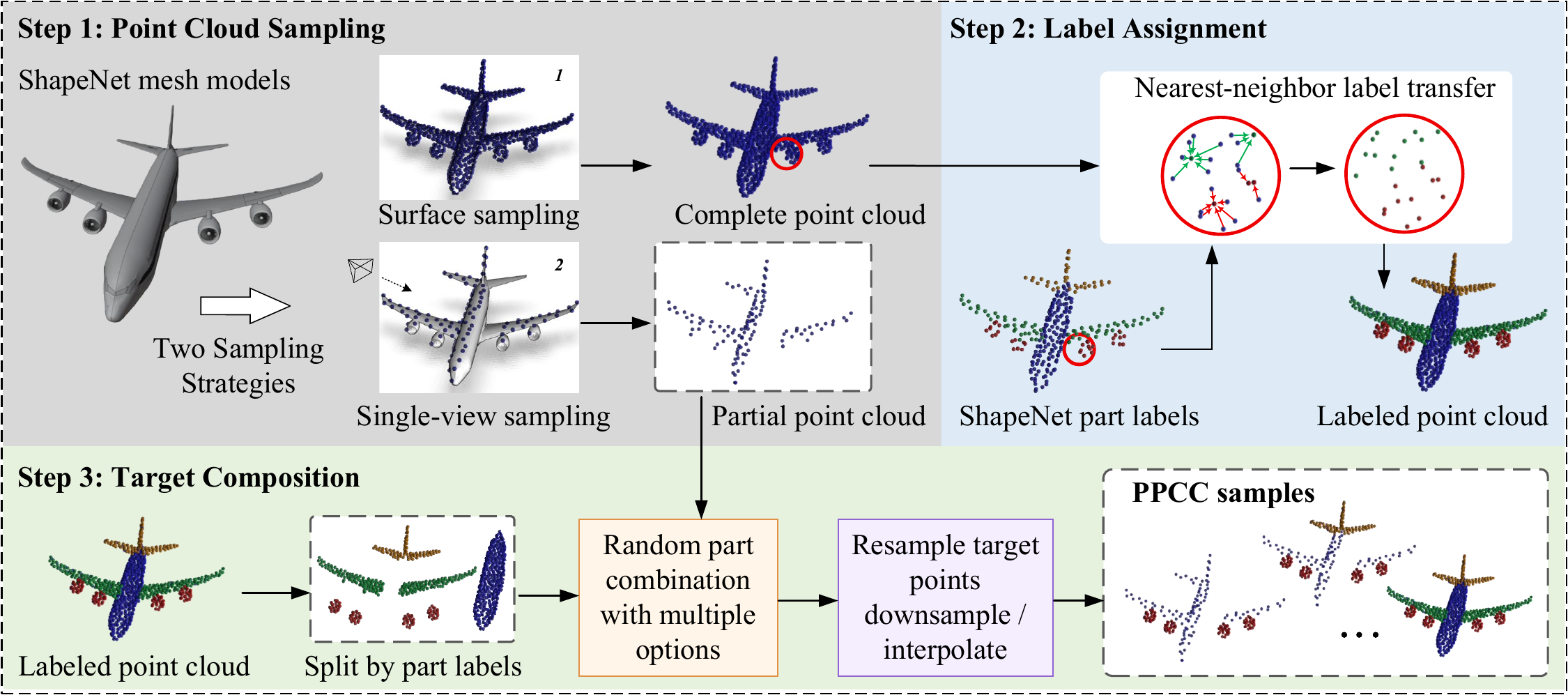}
\caption{Construction pipeline of the proposed PPCC dataset. ShapeNetPart annotations and PCN-style partial sampling are combined to generate paired partial inputs, part conditions, and target part point clouds.}
\label{fig:dataset_pipeline}
\end{figure*}

\section{PPCC Dataset}

In this section, we first introduce the data construction procedure for PPCC by combining ShapeNetPart~\cite{yi2016shapenetpart} annotations with the PCN~\cite{yuan2018pcn} data-generation protocol. ShapeNetPart provides point-level part labels, while PCN defines paired partial-complete sampling. Since their shared categories cover only airplane, car, chair, table, and lamp, we instead use ShapeNet~\cite{chang2015shapenet} meshes as source data, resample complete and partial point clouds following PCN, and derive target part point clouds from ShapeNetPart annotations. The PPCC dataset covers $16$ categories and contains $13631$, $500$, and $500$ partial point clouds for training, validation, and test, respectively. After pairing them with target part conditions and ground truths, the dataset includes $96701$ object files in total. The construction process is shown in Figure~\ref{fig:dataset_pipeline}.

\begin{figure*}[t]
\centering
\includegraphics[width=\textwidth]{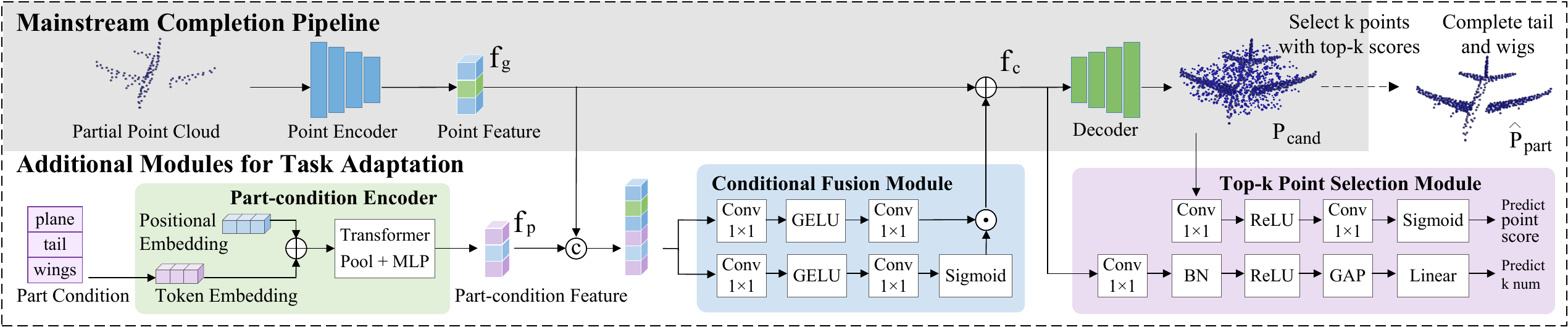}
\caption{Overall framework of the proposed part-condition adaptation mechanism. A part-condition encoder, conditional feature fusion module, and top-k point selection module are introduced to adapt mainstream point cloud completion pipelines.}
\label{fig:method_framework}
\end{figure*}

\subsection{Point Cloud Sampling}

For each ShapeNet mesh, we uniformly sample $16384$ surface points as the complete point cloud and generate the paired partial input by mesh-based single-view ray projection. A random horizontal camera view renders the mesh into a $2.5$D depth point cloud, retaining only visible surface points. Then, Farthest Point Sampling (FPS) technique is applied when the visible points exceed the target range. Thus, the partial inputs contain several hundred to several thousand points and reflect viewpoint occlusion rather than random deletion.

\subsection{Label Assignment}

Since the resampled complete point clouds have no direct part labels, we transfer labels from the corresponding annotated ShapeNetPart~\cite{yi2016shapenetpart} point cloud by nearest-neighbor assignment. Each sampled point receives the label of its closest annotated point, producing point-wise part labels for subsequent target composition.

\subsection{Target Composition}

Each labeled complete point cloud is decomposed into semantic part point clouds. For an object with \(n\) parts, we sample part combinations for \(k=1,\ldots,n\), merge the unchanged partial point cloud with the selected parts to form the target, and adapt the target size to $4096$, $8192$, or $16384$ points. These resolutions follow the MVP~\cite{pan2021vrcnet} benchmark for compatibility with existing fixed-size decoders. Oversized targets are randomly downsampled, while sparse targets are augmented by nearest-neighbor interpolation, with interpolated points projected back to the mesh surface. The paired partial input and target part point cloud form one ground-truth sample, and filenames record the category, object identifier, target size, and part combination.


To record the semantic information, we build a category vocabulary and a part vocabulary to map category and part names to discrete indices, respectively. During training, both vocabularies can be merged into a single token space: $0$ denotes padding, category tokens start at $1$, and the category vocabulary size offsets part tokens to avoid collisions. In this way, category and part fields parsed from each filename are converted into the category-part condition sequence.
More PPCC data construction details are provided in Extended version.

\section{The Proposed Method}

Given the PPCC dataset constructed above, the key modeling problem is how to make conventional point cloud completion networks respond to category-part conditions while preserving their original reconstruction ability. To this end, we build a lightweight adaptation framework for mainstream autoencoder-style completion methods by plugging in a part-condition encoder, a conditional feature fusion module, and a top-k point-count selection module. Meanwhile, the corresponding training objective function is adapted accordingly.

\subsection{Overall Framework}

Given a partial point cloud \(P_{in}\) and part condition \(z_p\), their geometric and conditional features are encoded in parallel:
\begin{equation}
f_g=E_p(P_{in}), \qquad f_p=E_c(z_p),
\end{equation}
where \(E_p(\cdot)\) denotes the original point cloud encoder of each mainstream completion method, see~\cite{xiang2021snowflakenet, yu2023adapointr, wang2024pointattn, zhu2025pointsea, yan2025symmcompletion} for example. \(E_c(\cdot)\) denotes the added part-condition encoder that maps category and part tokens into a representation, which is compatible with point cloud features.
The fusion module combines the geometric feature \(f_g\) and conditional feature \(f_p\):
\begin{equation}
f_c = \mathcal{F}(f_g, f_p),
\end{equation}
where \(\mathcal{F}(\cdot)\) denotes conditional fusion. It injects target part information into generation, guiding the decoder toward the specified local structure rather than only whole-shape recovery.
At the output stage, the model generates a fixed-size candidate point cloud:
\begin{equation}
P_{cand} = D(f_c), \quad P_{cand} \in \mathbb{R}^{N \times 3},
\end{equation}
where \(D(\cdot)\) is the original decoder and \(N\) is the number of candidate points. Since different parts and combinations require different output sizes, we adopt learned Top-k selection, which has been used in point cloud processing to retain informative point representations for subsequent reconstruction~\cite{fu2024aednet}. The module selects the final output from \(P_{cand}\) according to the ground-truth point count during training or the predicted point count during inference:
\begin{equation}
\hat{P}_{part}=\mathcal{S}_{\mathrm{top}k}(P_{cand},f_c),
\end{equation}
where \(\mathcal{S}_{\mathrm{top}k}(\cdot)\) denotes the Top-k Point Selection Module detailed below. It scores the candidates in \(P_{cand}\) and uses the ground-truth count during training or the count predicted from \(f_c\) during inference.

\subsection{Part-condition Encoder}

To convert discrete category-part conditions into continuous representations, we design a Token Embedding Encoder as follows.  For each sample, the condition consists of one category token and \(m\) target-part tokens, padded to the maximum sequence length \(L\):

\begin{equation}
T = [t_c,t_{p_1},\ldots,t_{p_m},\underbrace{0,\ldots,0}_{L-m-1}],
\end{equation}
where \(t_c\) denotes the category token, \(t_{p_i}\) is the \(i\)-th target-part token, and \(0\) pads sequences shorter than \(L\). Token and positional embeddings are added to obtain the initial condition feature:
\begin{equation}
X_0 = \operatorname{TokenEmb}(T) + \operatorname{PosEmb}(T).
\end{equation}
Token embeddings represent category and part semantics, positional embeddings preserve sequence order, and padding mask \(M\) excludes invalid tokens.
The initial feature \(X_0\) is processed by a lightweight Transformer~\cite{vaswani2017attention} encoder to model relationships between category and part tokens:
\begin{equation}
X = \operatorname{TransformerEncoder}(X_0, M).
\end{equation}
Unlike one-hot or multi-hot encoding, this design embeds part tokens into a continuous semantic space and captures interactions among multiple target parts.
Masked mean pooling over non-padding tokens yields a sequence-level condition representation:
\begin{equation}
f_T = \frac{1}{\sum_i (1-M_i)} \sum_{i=1}^{L} (1-M_i) X_i.
\end{equation}
A two-layer MLP projects the pooled feature to the same dimensionality as the global point cloud feature, yielding the final part-condition feature \(f_p\) :
\begin{equation}
f_p = \operatorname{MLP}(f_T).
\end{equation}

\subsection{Conditional Fusion Module}
The Global Feature Fusion module is designed to inject part conditions through gated residual fusion. Let \(f_g\) be the global point cloud feature and \(f_p\) be the condition feature. They are concatenated along the channel dimension:
\begin{equation}
f_{cat} = \operatorname{Concat}(f_g, f_p).
\end{equation}
The module predicts a gating weight and a condition-enhanced residual. The gating branch uses two \(1 \times 1\) convolutions followed by Sigmoid:
\begin{equation}
g = \sigma(\operatorname{Conv}_{1\times1}(\operatorname{GELU}(\operatorname{Conv}_{1\times1}(f_{cat})))) ,
\end{equation}
where \(g\) controls channel-wise condition injection. The projection branch produces the condition-induced residual:
\begin{equation}
\Delta f = \operatorname{Proj}(f_{cat}).
\end{equation}
The final representation is obtained by gated residual fusion:
\begin{equation}
f_c = f_g + g \odot \Delta f.
\end{equation}
This preserves the original feature \(f_g\) while adaptively modulating each channel with part information. Compared with direct concatenation replacement, gated residual fusion introduces part-conditioned control without disrupting the method representation.

\subsection{Top-k Point Selection Module}

Different semantic parts and part combinations vary substantially in geometric extent and therefore require different point-count scales. Using one fixed output count for all samples can produce inconsistent sampling densities, with small parts oversampled or large targets insufficiently represented. To balance output flexibility and training stability, we formulate point-count prediction as a three-class classification problem with $\mathcal{K}=\{K_1, K_2, K_3\}=\{4096,8192,16384\}$ and select $K$ points from the decoder output. The module therefore contains a point-count prediction branch and a point-scoring branch.
The decoder first produces a candidate point set \(P_{\mathrm{cand}}\) containing \(N=16384\) points, where each \(p_i\in P_{\mathrm{cand}}\) denotes one candidate:
\begin{equation}
p_i\in P_{\mathrm{cand}}\subset\mathbb{R}^{3}, \qquad i=1,\ldots,N.
\end{equation}
\textbf{The point-count branch} applies \(1\times1\) convolution, BatchNorm, ReLU, global average pooling, and a linear layer to the fused feature \(f_c\), yielding three logits:
\begin{equation}
q=\operatorname{Count}(f_c)=[q_1,q_2,q_3],
\end{equation}
where \(q_j\) corresponds directly to candidate count \(K_j\in\mathcal{K}\). At inference, the predicted count is determined by
\begin{equation}
\hat{y}=\arg\max_{j\in\{1,2,3\}}q_j,
\qquad K_{\mathrm{pred}}=K_{\hat{y}}.
\end{equation}
\textbf{The point-scoring branch} uses two \(1\times1\) convolutions and a Sigmoid function to assign each candidate a retention score:
\begin{equation}
s_i=\operatorname{Score}(p_i), \qquad s_i\in[0,1].
\end{equation}
Although differentiable gating facilitates gradient propagation~\cite{gao2019graphunets,luo2020dmr}, we favor 
a simple hard Top-$k$ strategy for training stability~\cite{wu2026pqdt}. The candidates are ranked by \(s_i\), and the \(K\) highest-scoring points form the final output:
\begin{equation}
\begin{aligned}
\hat{P}_{part}&=\operatorname{TopK}(P_{cand},s,K),\\
\text{with}\,\, K&=
\begin{cases}
K_{\mathrm{gt}}, & \text{training},\\
K_{\mathrm{pred}}, & \text{inference}.
\end{cases}
\end{aligned}
\end{equation}
During training, using \(K_{\mathrm{gt}}\) prevents an incorrect count prediction from directly distorting the Chamfer Distance and destabilizing geometric learning, while the count branch is learned through its classification loss. At inference, \(K_{\mathrm{pred}}\) enables the model to select an output scale without access to the ground truth.

\subsection{Loss Function}
To train the overall architecture, we augment the original completion objective with a top-k point-count prediction loss. The base reconstruction objective follows the original mainstream completion method, e.g.,~\cite{xiang2021snowflakenet, yu2023adapointr, wang2024pointattn, zhu2025pointsea, yan2025symmcompletion}, and is denoted as $\mathcal{L}_{base}$.
Using the count candidates \(K_j\in\mathcal{K}\) defined above, the ground-truth count is converted into the classification label
\begin{equation}
y_K=\arg\min_{j\in\{1,2,3\}}\left|K_{\mathrm{gt}}-K_j\right|.
\end{equation}
The point-count branch is then supervised by three-class cross-entropy:
\begin{equation}
\mathcal{L}_{topk}=\operatorname{CE}(q,y_K),
\end{equation}
where \(q\) denotes the point-count logits.
The total objective is
\begin{equation}
\mathcal{L}
=
\mathcal{L}_{base}
+
\lambda_{topk}\mathcal{L}_{topk},
\end{equation}
where \(\lambda_{topk}\) is the loss weighting factor. Although Top-$k$ performs subset selection, candidate points are generated under part conditioning, and $\mathcal{L}_{base}$ supervises only the selected points, enabling target-specific reconstruction rather than mere point extraction.

\section{Experiments}
We evaluate the proposed part-condition adaptation framework by training each baseline with its original configuration whenever possible, including optimizer, learning rate, batch size, schedule, and epoch settings. This keeps the comparison focused on the adaptation mechanism. More experiment details and analyses are provided in extended version.

\begin{table*}[t]
\centering
\caption{Comparison with mainstream point cloud completion methods on the PPCC dataset. The three groups (4096, 8192, and 16384) denote the total number of points in the target point clouds. Note that CD values are reported in units of \(10^{-3}\), the symbol \(\downarrow\) indicates lower is better, the symbol \(\uparrow\) indicates higher is better, and bold values denote the best results.}
\label{tab:baseline_comparison}
\renewcommand{\arraystretch}{1.15}
\resizebox{\textwidth}{!}{%
\begin{tabular}{lcccccccccccc}
\toprule
Method & \multicolumn{3}{c}{4096} & \multicolumn{3}{c}{8192} & \multicolumn{3}{c}{16384} & \multicolumn{3}{c}{Overall} \\
\cmidrule(lr){2-4}\cmidrule(lr){5-7}\cmidrule(lr){8-10}\cmidrule(lr){11-13}
& CD $\downarrow$ & Acc$_{\mathrm{num}}$ $\uparrow$ & Acc$_{\mathrm{part}}$ $\uparrow$
& CD $\downarrow$ & Acc$_{\mathrm{num}}$ $\uparrow$ & Acc$_{\mathrm{part}}$ $\uparrow$
& CD $\downarrow$ & Acc$_{\mathrm{num}}$ $\uparrow$ & Acc$_{\mathrm{part}}$ $\uparrow$
& CD $\downarrow$ & Acc$_{\mathrm{num}}$ $\uparrow$ & Acc$_{\mathrm{part}}$ $\uparrow$ \\
\midrule
GRNet+ & 1.0888 & 0.7878 & 0.0933 & 0.7271 & 0.8197 & 0.2171 & 0.2416 & 0.9455 & 0.5040 & 0.5263 & 0.8835 & 0.4012 \\
SnowflakeNet+ & 0.5760 & 0.8273 & 0.1603 & 0.4273 & 0.7432 & 0.3849 & 0.2361 & 0.9306 & 0.6996 & 0.3494 & 0.8635 & 0.5769 \\
AdaPoinTr+ & 0.4562 & 0.8201 & 0.1837 & 0.3348 & \textbf{0.8279} & 0.3734 & 0.1641 & 0.9542 & 0.7444 & 0.2631 & \textbf{0.8966} & 0.6082 \\
PointAttN+ & 0.7273 & 0.8237 & 0.2362 & 0.4225 & 0.8033 & \textbf{0.5444} & 0.1673 & 0.9529 & \textbf{0.8701} & 0.3390 & 0.8904 & \textbf{0.7347} \\
PointSea+ & 0.5292 & 0.8165 & 0.1924 & 0.3011 & 0.8060 & 0.4095 & 0.1422 & 0.9442 & 0.8451 & 0.2564 & 0.8849 & 0.6858 \\
SymmCompletion+ & \textbf{0.4150} & \textbf{0.8345} & \textbf{0.3440} & \textbf{0.2503} & 0.8087 & 0.5362 & \textbf{0.1324} & \textbf{0.9554} & 0.8011 & \textbf{0.2163} & 0.8952 & 0.6975 \\
\bottomrule
\end{tabular}
}
\end{table*}

\begin{figure*}[!t]
\centering
\includegraphics[width=\textwidth]{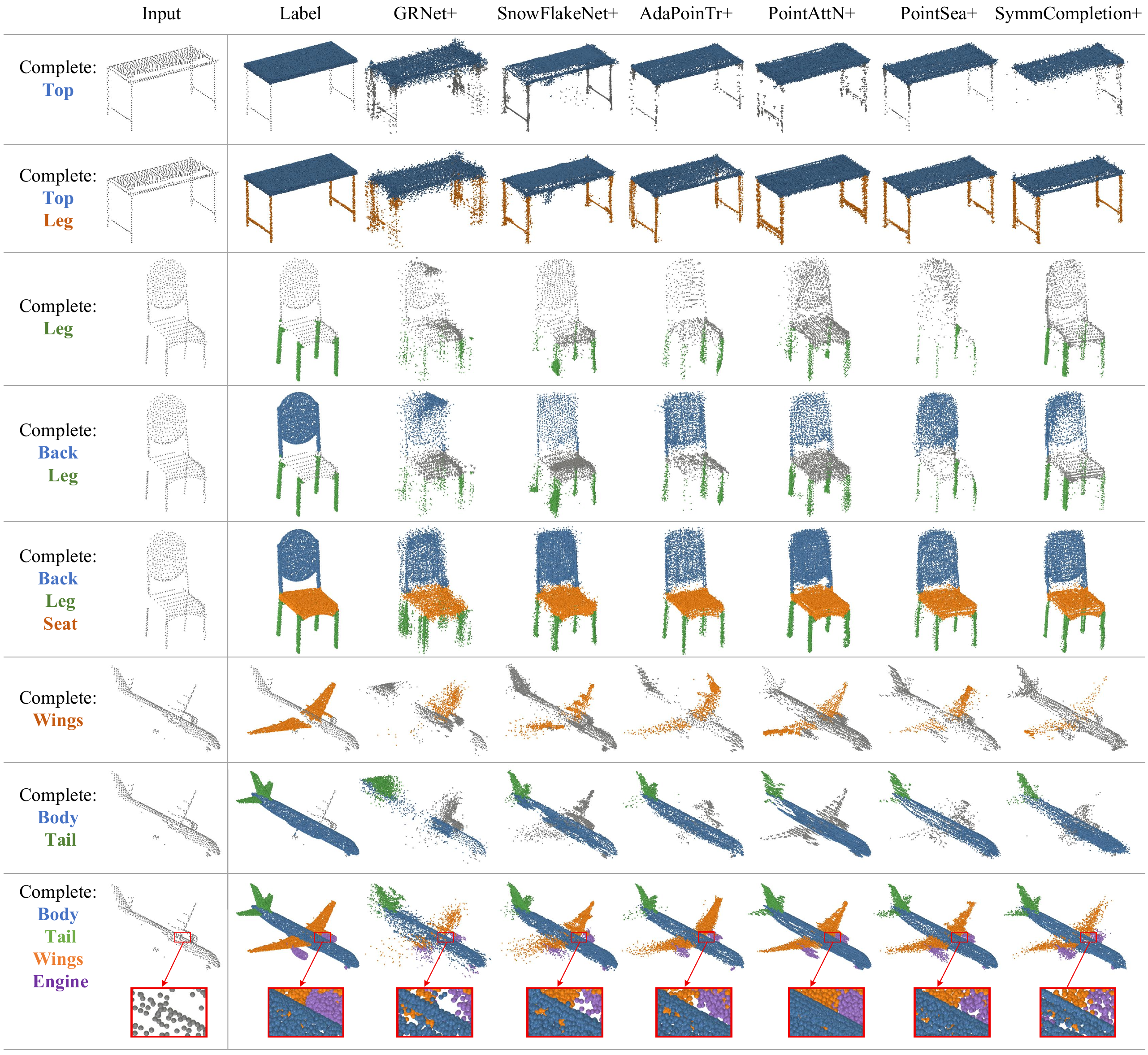}
\caption{Qualitative results of different completion models on the PPCC dataset. Different colors denote distinct semantic part regions, while gray denotes observed non-target geometry retained from the partial input. The final row presents magnified local crops of each method's completion result for the corresponding sample.}
\label{fig:qualitative_result}
\end{figure*}

\subsection{Evaluation Metrics}

We evaluate geometric accuracy, point-count prediction, and part-level reconstruction quality using $CD$, $Acc_{num}$, $Acc_{part}$, respectively, with greater emphasis on $Acc_{part}$.


\textbf{Chamfer Distance} measures the discrepancy between the predicted and ground-truth part point clouds:
\begin{equation}
\operatorname{CD}(P,\hat{P})=
\frac{1}{|P|}\sum_{p\in P}\min_{\hat{p}\in \hat{P}}\|p-\hat{p}\|_2^2
+
\frac{1}{|\hat{P}|}\sum_{\hat{p}\in \hat{P}}\min_{p\in P}\|\hat{p}-p\|_2^2 .
\end{equation}
where \(P\) and \(\hat{P}\) denote the ground-truth and predicted point clouds.


\textbf{Point-Count Prediction Accuracy} evaluates whether the predicted count \(\hat{K}_i\) matches the ground-truth count \(K_i\):
\begin{equation}
\operatorname{Acc}_{num}
=
\frac{1}{N}\sum_{i=1}^{N}\mathbf{1}(\hat{K}_i=K_i).
\end{equation}
where \(N\) is the number of samples.


\textbf{Part Reconstruction Accuracy} evaluates whether each target part is successfully recovered. Motivated by prior work distinguishing full and partial point-cloud matches through spatial overlap and matched instances~\cite{feng2025partially}, our metric combines semantic assignment with geometric coverage. And following ShapeNetPart~\cite{yi2016shapenetpart}, we first assign part labels to predicted points by nearest-neighbor label transfer from the corresponding complete object point cloud. For each ground-truth target part, we compute a part-specific threshold \(\tau\) as the average 10-nearest-neighbor distance over its points. After extracting predicted points assigned to the same part, a ground-truth point is counted as correct if at least one predicted point lies within \(\tau\). Let \(r_m\) denote the proportion of correctly reconstructed points in the \(m\)-th target part. We adopt a simple majority-coverage criterion: a part is considered successfully reconstructed when \(r_m>r_{thr}\), where \(r_{thr}\) is empirically set to 0.5 in our experiments. The part reconstruction accuracy is defined as
\begin{equation}
\operatorname{Acc}_{part}
=
\frac{1}{M}\sum_{m=1}^{M}\mathbf{1}(r_m>r_{thr}),
\end{equation}
where \(M\) is the number of target parts. 

It is noted that the sampling count is directly predicted during inference, and an incorrect count creates a cardinality mismatch that affects the calculation of \(\operatorname{Acc}_{part}\). We therefore identify the point cloud with more points, compute part-wise sampling quotas from its own part proportions, and apply FPS within each part until its total point count matches that of the smaller point cloud.

\subsection{Experiment Results}

To validate the adaptation framework on the PPCC dataset, we adapt GRNet~\cite{xie2020grnet}, SnowflakeNet~\cite{xiang2021snowflakenet}, AdaPoinTr~\cite{yu2023adapointr}, PointAttN~\cite{wang2024pointattn}, PointSea~\cite{zhu2025pointsea}, and SymmCompletion~\cite{yan2025symmcompletion} while retaining their original pipelines and adding condition encoding, feature fusion, and point-count selection. The variants with ``+'' in Table~\ref{tab:baseline_comparison} retain their baseline configurations and support conditions from individual parts to the full part set. With all part IDs specified, the task reduces to whole-shape completion, while the conditional modules remain active and top-k retains all 16384 candidate points.

Table~\ref{tab:baseline_comparison} reveals complementary strengths across adapted methods. In this table, SymmCompletion+ achieves the lowest CD, AdaPoinTr+ the highest Acc$_{\mathrm{num}}$, and PointAttN+ the highest Acc$_{\mathrm{part}}$, whereas GRNet+ records the highest CD  and lowest Acc$_{\mathrm{part}}$. Across output scales, most methods show decreasing CD and increasing Acc$_{\mathrm{part}}$ from 4096 to 16384 points, indicating that smaller targets are harder to reconstruct and localize. Overall, no single completion model dominates all metrics, highlighting the challenge of jointly modeling geometry, output scale, and part semantics.

Figure~\ref{fig:qualitative_result} shows that the adapted methods generally respond to the specified conditions and place generated regions near their expected positions, supporting the applicability of the framework across different completion models. Nevertheless, representative failures include noisy or distorted geometry in GRNet+ and AdaPoinTr+, missed target parts in PointSea+, non-target generation in SnowflakeNet+ and PointAttN+, and loss of visible input geometry in SymmCompletion+. These results show that the proposed PPCC methods jointly maintain geometric quality, target completeness, condition selectivity, and input preservation.

\subsection{Ablation Study}

\begin{table}[t]
\centering
\caption{Ablation of the Conditional Fusion Module on the PPCC dataset. The w/ and w/o columns denote models with and without the module, respectively. 
}
\label{tab:fusion_ablation}
\renewcommand{\arraystretch}{1.12}
\setlength{\tabcolsep}{2.5pt}
\resizebox{\columnwidth}{!}{%
\begin{tabular}{lcccccc}
\toprule
Method
& \multicolumn{2}{c}{CD \(\downarrow\)}
& \multicolumn{2}{c}{Acc$_{\mathrm{num}}$ \(\uparrow\)}
& \multicolumn{2}{c}{Acc$_{\mathrm{part}}$ \(\uparrow\)} \\
\cmidrule(lr){2-3}\cmidrule(lr){4-5}\cmidrule(lr){6-7}
& w/ & w/o & w/ & w/o & w/ & w/o \\
\midrule
GRNet+ & 0.5263 & \textbf{0.4711} & \textbf{0.8835} & \textbf{0.8835} & \textbf{0.4012} & 0.3993 \\
SnowflakeNet+ & \textbf{0.3494} & 0.4256 & 0.8635 & \textbf{0.8918} & \textbf{0.5769} & 0.5499 \\
AdaPoinTr+ & \textbf{0.2631} & 0.3347 & \textbf{0.8966} & 0.8925 & 0.6082 & \textbf{0.6398} \\
PointAttN+ & \textbf{0.3390} & 0.3567 & 0.8904 & \textbf{0.8959} & \textbf{0.7347} & 0.7301 \\
PointSea+ & \textbf{0.2564} & 0.2588 & 0.8849 & \textbf{0.8890} & \textbf{0.6858} & 0.6395 \\
SymmCompletion+ & \textbf{0.2163} & 0.2272 & \textbf{0.8952} & 0.8815 & \textbf{0.6975} & 0.6776 \\
\bottomrule
\end{tabular}
}
\end{table}

In this section, we conduct an ablation study by removing the conditional fusion module and directly adding the features. Table~\ref{tab:fusion_ablation} isolates the Conditional Fusion Module for ablation study. This module reduces CD for most models, notably on SnowflakeNet+ and AdaPoinTr+. Acc$_{\mathrm{part}}$ also improves for five models, most notably on PointSea+, indicating that semantic injection helps localize and reconstruct the requested parts. Exceptions are model-dependent: GRNet+ slightly improves Acc$_{\mathrm{part}}$ but raises CD, while AdaPoinTr+ improves CD and Acc$_{\mathrm{num}}$ but reduces Acc$_{\mathrm{part}}$. Acc$_{\mathrm{num}}$ improves for two models, remains unchanged for GRNet+, and decreases for three others, reflecting its separately optimized classification branch. Overall, the module provides broad geometric and semantic benefits, although its interaction with each completion method remains non-uniform.

\section{Discussion}

We introduce part-conditioned point cloud completion and equip mainstream completion models with lightweight adaptation modules to reconstruct specified parts from input part IDs. By converting segmentation annotations into part-level supervision, our framework supports single- and multi-part completion and enables completion methods to respond to part conditions. Nevertheless, quantitative and qualitative results show that performance remains sensitive to the completion method, target composition, and output scale. The loss of visible non-target geometry suggests introducing explicit input-preservation constraints rather than relying only on global reconstruction losses.

Future work will investigate hierarchical condition modeling to improve small-part and multi-part completion while reducing condition leakage. Moreover, broader generalization could be explored by extending the synthetic benchmark to more diverse part combinations. We will extend discrete part IDs to language-based or open-vocabulary conditions and learn category-invariant part representations. Evaluation on real scans, noisy observations, and unseen categories will improve robustness and generalization of the task.

\section*{Acknowledgments}
This work was supported in part by the Guangdong Provincial Department of Science and Technology (2023CX10X070), the Guangdong Provincial Key Laboratory of Human Digital Twin (2022B1212010004), the Guangzhou Basic and Applied Basic Research Foundation (2024A04J6311), and the Shenzhen Holdfound Foundation Endowed Professorship. This work is partially supported by the High Performance Computing Platform of South China University of Technology.

\bibliography{aaai2027}

\newpage

\frenchspacing

\pdfinfo{
/TemplateVersion (2027.1)
}

\setcounter{secnumdepth}{0}

\newcommand{\supplementarytitle}{%
  \par\noindent{\Large\bfseries Supplementary Material\par}%
  \vspace{1.2em}%
}
\newcommand{\appendixheading}[1]{%
  \par\addvspace{0.8em}%
  {\centering\large\bfseries Appendix #1\par}%
  \nobreak\vspace{0.35em}%
}

\def\cred{\textcolor{red}}
\def\cgreen{\textcolor{green}}
\def\cblue{\textcolor{blue}}
\def\cmag{\textcolor{magenta}}
\definecolor{darkgreen}{rgb}{0., 0.4, 0.}
\newcommand{\cdgreen}{\textcolor{darkgreen}}
\newcommand{\csgreen}{\textcolor{Green}}

\supplementarytitle
\appendixheading{A}

\noindent\textbf{PPCC construction overview.}
This appendix supplements the PPCC dataset construction procedure described in the main paper. For each partial observation, we identify the corresponding complete object and decompose its annotated point cloud into semantic parts. One or more target parts are then selected and combined with the unchanged partial observation to construct completion samples at predefined point-count scales. When a selected part contains insufficient points, new points are generated by local interpolation and constrained to the corresponding object surface. Repeating this process with different numbers of selected parts produces targets ranging from single-part recovery to complete-object reconstruction.

\noindent\textbf{Random part combinations.}
Assume that an object contains \(n\) part clouds, ordered by the numerical values of their filenames. For each \(k\in\{1,\ldots,n-1\}\), the script randomly draws one subset \(S_k\) from all \(k\)-part combinations; for \(k=n\), it always selects the complete part set:
\begin{equation}
\begin{aligned}
\mathcal{C}_k &= \{S\subseteq\{1,\ldots,n\}: |S|=k\},\\
S_k &\sim \operatorname{Uniform}(\mathcal{C}_k), \quad k<n,\\
S_n &= \{1,\ldots,n\}.
\end{aligned}
\end{equation}
Thus, each partial observation normally yields \(n\) candidate samples, ranging from single-part completion to completion of all parts. For example, an object with four parts may produce the combinations \(\{2\}\), \(\{1,4\}\), \(\{1,2,3\}\), and \(\{1,2,3,4\}\). The raw merged sample is
\begin{equation}
P_{\mathrm{raw}}=P_{\mathrm{partial}}\cup
\left(\bigcup_{j\in S_k}P_j\right).
\end{equation}
The partial cloud is retained without resampling; only the selected part clouds are adjusted.

\noindent\textbf{Point-count discretization.}
Let \(R=|P_{\mathrm{partial}}|+\sum_{j\in S_k}|P_j|\) be the raw merged cardinality. The target output count is assigned by
\begin{equation}
K=
\begin{cases}
\text{discard}, & R<2048,\\
4096, & 2048\le R<6144,\\
8192, & 6144\le R<12288,\\
16384, & R\ge12288.
\end{cases}
\end{equation}
For a retained sample, the target cardinality of the selected part cloud is \(K_{\mathrm{part}}=K-|P_{\mathrm{partial}}|\). This design preserves the original partial observation and adjusts only the newly merged part points.

\noindent\textbf{Adaptive part sampling.}
When the selected parts contain more than \(K_{\mathrm{part}}\) points, random sampling without replacement is applied. When they contain fewer points, new points are generated rather than duplicated. For each new point, the script selects an existing point and its nearest neighbor, uses their midpoint as an initial coordinate, and projects that coordinate back to the surface of the corresponding ShapeNet mesh. Its normal is obtained by averaging and normalizing the endpoint normals, while its semantic label is randomly inherited from one endpoint.

\noindent\textbf{Mesh-surface projection.}
The vertices and faces are loaded, and polygonal faces are triangulated. To avoid exhaustively testing every triangle, a k-dimensional tree (KD-tree) is constructed from triangle centroids. For each interpolated point, the 32 nearest centroid triangles are retrieved as candidates; the exact closest point on each candidate triangle is then computed, and the minimum-distance projection is retained. This nearest-neighbor midpoint and mesh-projection procedure keeps inserted points close to the actual object surface.

\noindent\textbf{Output representation.}
Each output filename follows
\begin{equation}
\texttt{categoryID\_modelID\_K\_partIDs.npy}.
\end{equation}
For example, \texttt{03001627\_abc123\_8192\_1\_3\_4.npy} denotes an 8192-point sample formed from the original partial observation and Parts 1, 3, and 4. Dense part points are expected to contain at least seven fields, \((x,y,z,n_x,n_y,n_z,\mathrm{label})\), because interpolation uses coordinates, normals, and semantic labels. It is noted that surface normals are not used in our experiments. They are precomputed for potential use as additional input features.

\noindent\textbf{Implementation notes.}
No fixed random seed is used; consequently, repeated runs may select different part combinations, downsampled points, and interpolated points. Therefore, before lower-count filtering, the executed procedure generates one candidate for each selected part count \(k=1,\ldots,n\), rather than using those unused sampling parameters.


\appendixheading{B}

\setcounter{table}{2}
\begin{table}[t]
\centering
\caption{Training configurations of the adapted completion methods.}
\label{tab:supp_training_settings}
\small
\setlength{\tabcolsep}{3.2pt}
\renewcommand{\arraystretch}{1.08}
\resizebox{\columnwidth}{!}{%
\begin{tabular}{lcccc}
\toprule
Method & Optimizer & Learning rate & Batch size & Epochs \\
\midrule
GRNet+          & Adam  & 0.0001 & 32 & 150 \\
SnowflakeNet+   & Adam  & 0.001 & 64 & 300 \\
AdaPoinTr+      & AdamW & 0.0001 & 16 & 600 \\
PointAttN+      & Adam  & 0.0001 & 32 & 400 \\
PointSea+       & Adam  & 0.0001 & 12 & 400 \\
SymmCompletion+ & AdamW & 0.0002 & 32 & 420 \\
\bottomrule
\end{tabular}%
}
\end{table}

\setcounter{figure}{4}
\begin{figure*}[!t]
\centering
\includegraphics[width=\textwidth]{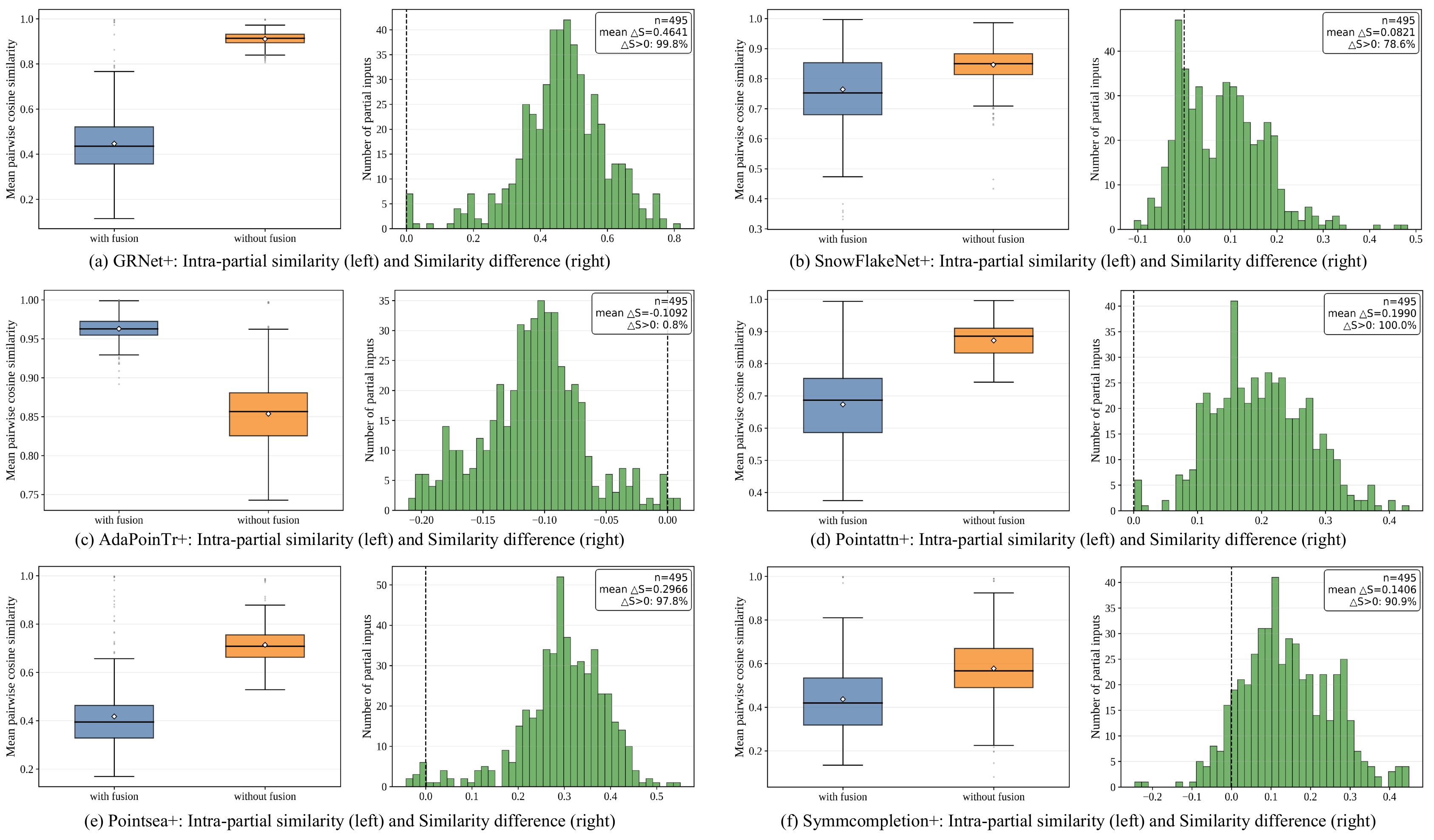}
\caption{Feature-separability analysis of representations extracted after the Conditional Fusion Module and before the top-k selector; for the w/o variant, features are taken from the corresponding network position. Each subfigure corresponds to one adapted completion method. The left boxplot compares the mean pairwise cosine similarity \(S_i\) among different condition-guided completion features from the same partial input, with lower values indicating stronger separability. The right histogram shows \(\Delta S_i=S_i^{\mathrm{without}}-S_i^{\mathrm{with}}\); the dashed line marks zero, and \(\Delta S_i>0\) indicates that fusion reduces feature similarity. The inset reports the number of partial inputs, mean \(\Delta S_i\), and percentage of positive differences.}
\label{fig:supp_feature_similarity}
\end{figure*}

\noindent\textbf{Experimental settings.}
All experiments are implemented in PyTorch 2.1.0 and conducted on a workstation running Ubuntu 22.04.5 LTS with an Intel Xeon Platinum 8469C CPU, 512 GB RAM, and an NVIDIA GeForce RTX 4090 GPU. We set \(\lambda_{topk}\) to \(0.01\) and retain the optimizer and training schedule of each original completion method when adapting it to PPCC. The model-specific configurations are summarized in Table~\ref{tab:supp_training_settings}.

\noindent\textbf{Part-condition Encoder Implementation.}
The several supported completion architectures use the same TokenEmbeddingEncoder structure and token input format. Category and part IDs are numbered, padded, and stored as integer tensors (\texttt{torch.long}):
\begin{equation}
\mathbf{T}\in\mathbb{N}^{B\times L_t}, \qquad L_t\leq32,
\end{equation}
where \(B\) is the batch size and \(L_t\) is the token-sequence length; in implementation, \(\texttt{token\_ids.shape}=[B,L_t]\). Token and positional embeddings are processed by a Transformer encoder, followed by valid-token mean pooling and feature projection. The encoder consistently outputs
\begin{equation}
\mathbf{F}_t^{(0)}=E_c(\mathbf{T})
\in\mathbb{R}^{B\times C\times1},
\end{equation}
where \(C\) is matched to the geometric feature dimension of each completion method. Thus, the methods differ only in \(C\) and in whether the singleton length dimension is expanded to multiple queries or key points before fusion. Table~\ref{tab:token_encoder_output} summarizes these dimensions.

\begin{table}[t]
\centering
\caption{Token input, encoder output, and actual fusion-input dimensions for the six supported completion architectures.}
\label{tab:token_encoder_output}
\small
\setlength{\tabcolsep}{3.2pt}
\renewcommand{\arraystretch}{1.08}
\resizebox{\columnwidth}{!}{%
\begin{tabular}{lccc}
\toprule
Method & Token input & Encoder output & Fusion input \\
\midrule
GRNet+ & $[B,L_t]$ & $[B,2048,1]$ & $[B,2048,1]$ \\
SnowflakeNet+ & $[B,L_t]$ & $[B,512,1]$ & $[B,512,1]$ \\
AdaPoinTr+ & $[B,L_t]$ & $[B,384,1]$ & $[B,384,M]$ \\
PointAttN+ & $[B,L_t]$ & $[B,512,1]$ & $[B,512,1]$ \\
PointSea+ & $[B,L_t]$ & $[B,512,1]$ & $[B,512,1]$ \\
SymmCompletion+ & $[B,L_t]$ & $[B,128,1]$ & $[B,128,512]$ \\
\bottomrule
\end{tabular}
}
\end{table}

For AdaPoinTr+, \(M\) is the runtime number of Transformer queries. Training appends 64 denoising queries to the 512 reconstruction queries, giving \(M=576\); inference uses only the 512 reconstruction queries. SymmCompletion+ instead expand the singleton dimension to fixed lengths of 512 key points, respectively.

\noindent\textbf{Conditional fusion implementation.}
We introduce the same Conditional Fusion Module into all completion methods to inject the semantic prior encoded from category and part tokens into point-cloud features. The Part-condition Encoder first aggregates the input token sequence into a global semantic feature. This feature is then concatenated with a key geometric feature and adaptively integrated through gated residual fusion:
\begin{equation}
F_{\mathrm{fused}}=F_{\mathrm{point}}+
G([F_{\mathrm{point}},F_{\mathrm{token}}])\odot
P([F_{\mathrm{point}},F_{\mathrm{token}}]),
\end{equation}
where \(F_{\mathrm{point}},F_{\mathrm{token}}\in\mathbb{R}^{C}\), \(G(\cdot)\) is a sigmoid gating branch, and \(P(\cdot)\) is a feature projection branch. For query-wise fusion, \(F_{\mathrm{token}}\) is broadcast to all queries. The gate dynamically controls semantic injection according to the current geometry, reducing interference compared with direct concatenation or addition.

Because the six completion methods use different generation pipelines, fusion is applied at the feature stage that directly conditions subsequent reconstruction. Global-feature-driven methods fuse the semantic feature into their latent representation; query-driven Transformers fuse it with each query; and multi-stage refinement methods inject it into the encoder output or partial feature before refinement. Table~\ref{tab:supp_fusion_positions} lists the exact implementation for each method.

\begin{table}[t]
\centering
\caption{Conditional feature fusion in the adapted completion methods.}
\label{tab:supp_fusion_positions}
\small
\setlength{\tabcolsep}{3pt}
\renewcommand{\arraystretch}{1.08}
\resizebox{\columnwidth}{!}{%
\begin{tabular}{lll}
\toprule
Method & Fused feature & Fusion position \\
\midrule
GRNet+          & Global latent feature & After fc5, before fc6/deconv \\
SnowflakeNet+   & Global feature \(feat\) & After feature extractor, before decoder \\
AdaPoinTr+      & Transformer query \(q\) & After base model, before denoise/rebuild \\
PointAttN+      & Global feature \(feat_g\) & After encoder, before refinement \\
PointSea+       & Global feature \(feat_g\) & After encoder, before refinement \\
SymmCompletion+ & Partial/key features & After LSTNet, before SGFormer \\
\bottomrule
\end{tabular}%
}
\end{table}

\noindent\textbf{Grouped loss computation.}
PPCC samples use one of three target cardinalities, \(\mathcal{K}=\{4096,8192,16384\}\), so a mini-batch may contain point clouds of different lengths that cannot be stacked for a single matrix-based loss computation. Computing the loss independently for every sample would require up to one loss call per sample and substantially reduce training efficiency. We therefore partition each mini-batch by target cardinality, stack the predictions and ground truths within each nonempty group, and evaluate the loss in parallel for that group. This preserves the original sample-wise loss while reducing a mini-batch to at most three batched loss computations. The same grouping strategy is used whenever variable-cardinality outputs are evaluated during testing.

\appendixheading{C}

\noindent\textbf{Feature separability analysis.}
Figure~\ref{fig:supp_feature_similarity} analyzes how the Conditional Fusion Module changes the global representations used to generate different completion targets from the same partial input. For each completion method, we load variants with and without fusion and extract the feature immediately after the fusion position and before the top-k selector on identical test samples. This feature directly conditions subsequent point selection and therefore reflects the model state before its final completion decision. A captured feature in \(\mathbb{R}^{C\times N}\) is average-pooled over its spatial or token dimension; an already global feature in \(\mathbb{R}^{C}\) is used directly.

Samples sharing the same partial input \(p_i\) are grouped as different condition-guided completion targets,
\begin{equation}
p_i\rightarrow\{c_{i1},\ldots,c_{ik_i}\},\qquad
\mathcal{F}_i=\{f_{i1},\ldots,f_{ik_i}\}.
\end{equation}
Let \(m_i=|\mathcal{F}_i|\) denote the number of captured feature vectors. Following the implementation, each vector is normalized as \(\tilde{f}_{ij}=f_{ij}/\max(\lVert f_{ij}\rVert_2,\epsilon)\), where \(\epsilon=10^{-12}\), and groups with \(m_i<2\) are excluded. We then average the cosine similarities of all non-repeated feature pairs:
\begin{equation}
S_i=\frac{1}{\binom{m_i}{2}}
\sum_{1\leq a<b\leq m_i}
\tilde{f}_{ia}^{\top}\tilde{f}_{ib},\qquad m_i\geq2.
\end{equation}
For example, if one partial input has three condition-guided completion features \(f_1,f_2,f_3\), the evaluated pairs are \((f_1,f_2)\), \((f_1,f_3)\), and \((f_2,f_3)\), giving
\[
\begin{aligned}
S_i=\frac{1}{3}\big[&\cos(f_1,f_2)+\cos(f_1,f_3)\\
&+\cos(f_2,f_3)\big].
\end{aligned}
\]
A higher \(S_i\) means that the completion modes have more similar features, whereas a lower value indicates stronger separation in feature space. For each partial input, we further define
\begin{equation}
\Delta S_i=S_i^{\mathrm{without}}-S_i^{\mathrm{with}}.
\end{equation}
Thus, \(\Delta S_i>0\) indicates that fusion lowers feature similarity and improves the separability of multiple completion modes.

As shown in Figure~\ref{fig:supp_feature_similarity}, fusion lowers intra-partial feature similarity for five of six methods. GRNet+, PointAttN+, and PointSea+ show the largest mean \(\Delta S\) values: 0.4641, 0.1990, and 0.2966. SnowflakeNet+ and SymmCompletion+ yield positive shifts for 78.6\% and 90.9\% of evaluated partial inputs. AdaPoinTr+ is the exception, with mean \(\Delta S=-0.1092\) and only 0.8\% positive groups, indicating more similar target-conditioned features after fusion. This agrees with its Acc$_{\mathrm{part}}$ decrease in the main-paper ablation, while the overall trend further supports conditional fusion in separating multiple completion targets from the same partial observation.

\end{document}